\documentclass[10pt,journal,compsoc]{IEEEtran}
\usepackage{graphicx,xcolor}
\usepackage{amsmath,amssymb,amsthm}
\usepackage{booktabs,multirow,array}
\usepackage{microtype}
\usepackage{placeins}
\usepackage{tikz}
\usepackage{helvet}
\usetikzlibrary{arrows.meta,calc,backgrounds}
\usepackage{url}
\newcommand{\R}{\mathbb R}
\newcommand{\E}{\mathbb E}
\newcommand{\method}{CoFa-Plan}
\DeclareMathOperator*{\argmin}{arg\,min}

\newtheorem{proposition}{Proposition}

\newcommand{\figref}[1]{Fig.~\ref{#1}}
\newcommand{\tabref}[1]{Tab.~\ref{#1}}
\definecolor{linkblue}{rgb}{0.15,0.30,0.50}

\usepackage[nocompress]{cite}
\usepackage{stfloats}
\usepackage{algorithmic}
\usepackage[hidelinks]{hyperref}
\renewcommand{\thesection}{\Roman{section}}
\renewcommand{\thesectiondis}{\thesection.}
\renewcommand{\thesubsection}{\mbox{\thesection-\Alph{subsection}}}
\renewcommand{\thesubsectiondis}{\Alph{subsection}.}
\renewcommand{\thesubsubsection}{\thesubsection\arabic{subsubsection}}
\renewcommand{\thesubsubsectiondis}{\arabic{subsubsection})}
\renewcommand{\thetable}{\Roman{table}}
\makeatletter
\let\CofaDefaultTextBottom\@textbottom
\def\@textbottom{%
  \ifnum\c@page=2\relax
    \if@firstcolumn
      \CofaDefaultTextBottom
    \else
      \vskip 0pt plus .0001fil\relax
    \fi
  \else
    \CofaDefaultTextBottom
  \fi
}
\makeatother
\newcommand{\PaperTitle}{CoFa-Plan: Compact Factorized World Models for Generative Visual Planning}
\newcommand{\PaperAuthorNames}{Yilun Wu, Yunjian Zhang, Aobo Li, Mu-Jiang-Shan Wang, Mikael Gidlund, and Hong-Yu An}
\newcommand{\PaperAuthorText}[1]{#1}
\newcommand{\PaperAuthors}{%
  \PaperAuthorText{\PaperAuthorNames}%
  \thanks{\PaperAuthorText{\emph{(Corresponding author: Mu-Jiang-Shan Wang.)}}}%
  \IEEEcompsocitemizethanks{%
    \IEEEcompsocthanksitem \PaperAuthorText{Yilun Wu, Yunjian Zhang, Aobo Li, and Mu-Jiang-Shan Wang are with Shenzhen Kaihong Digital Industry Development Co., Ltd., Shenzhen, China (e-mail: wuyilun310@gmail.com, yunjzhang@xmu.edu.cn, and ali09@qub.ac.uk).}%
    \IEEEcompsocthanksitem \PaperAuthorText{Mu-Jiang-Shan Wang is also with Harbin Institute of Technology, China (e-mail: wmjsdr0@gmail.com, alternate e-mail: wangmujiangshan-qy@kaihong.com).}%
    \IEEEcompsocthanksitem \PaperAuthorText{Mikael Gidlund is with the Department of Computer and Electrical Engineering, Mid Sweden University, Sundsvall SE-851\,70, Sweden (e-mail: mikael.gidlund@miun.se).}%
    \IEEEcompsocthanksitem \PaperAuthorText{Hong-Yu An is with the State Key Laboratory of Internet of Things for Smart City (SKL-IoTSC), University of Macau, Taipa, Macau, China (e-mail: yc48116@connect.um.edu.mo).}%
  }%
}

\begin{document}
\bstctlcite{IEEEexample:BSTcontrol}
\title{\PaperTitle}
\author{\PaperAuthors}
\hypersetup{pdfauthor={\PaperAuthorNames}}
\IEEEtitleabstractindextext{%
\begin{abstract}
Visual goal-conditioned planning depends on the state used for subsequent prediction and action construction. We present CoFa-Plan, a factorized world model and generative planner that carries physical corrections and predicted action consequences into subsequent computation. Training uses physical labels for configuration, dynamics, and relations. At deployment, the planner uses RGB observations, a goal image, and executed actions. Correction writeback retains jointly adjusted configuration, relations, and dynamics offsets in the recurrent state. Predicted-state decoding constructs each action chunk from the preceding chunk's predicted arrival state toward the next generated waypoint. We derive a weighted error decomposition for physical projection and test writeback under both training and rollout interventions. On shared Reacher paths, decoding each action chunk from its predicted arrival state raised selected-candidate success from 70\% to 96\% across two additional planner initializations. The compact system achieves 98.43\% mean success across four environments and three independent training runs with approximately 6.6 million deployed parameters. On 250 long-horizon Cube-double tasks, the Large configuration achieves 81.2\% success with a 53.22\,ms median end-to-end latency of a warmed first planning call.

\end{abstract}
}
\maketitle
\IEEEdisplaynontitleabstractindextext
\section{Introduction}
\label{sec:intro}
A goal image specifies a desired configuration. Reaching it requires a dynamic state: two visually similar arm poses can demand different torques when their velocities differ, and a push depends on both object geometry and the motion that precedes contact. World models learn predictive representations for planning from images~\cite{hafner2019planet,lewm2026}. Efficient visual planning therefore needs a representation that supports goal comparison, predicts action consequences, and turns a proposed route into actions without repeatedly solving a large search problem.

These requirements meet at a precise computational question: \emph{which state should the next prediction or action use?} State factorization separates goal-relevant configuration from dynamic memory and provides supervised physical readouts~\cite{firmwm2026}. Generative trajectory priors support plan synthesis~\cite{janner2022diffuser}, with LeFlow connecting latent path generation, inverse dynamics, and frozen-world-model ranking~\cite{leflow2026}. Independently predicted physical quantities can disagree with their defining relations. A generated waypoint, in turn, describes an intended configuration rather than the configuration reached by the preceding action. The state used next should incorporate both the physical correction and the predicted consequence of acting.

We introduce \method, a compact factorized world model with two connected mechanisms. First, \emph{correction writeback} carries a joint physical adjustment into the recurrent state. Configuration and relation coordinates are updated together, and a dynamics offset preserves the correction in subsequent readouts. Second, \emph{predicted-state decoding} uses this evolving state to construct action chunks. A flow model generates an observable path; an inverse dynamics model (IDM) targets the next waypoint from the predicted arrival state; the world model advances that state before the next action is constructed. After execution, new RGB observations and executed actions initialize the next planning cycle.

The design links a predictive state to an observable planning representation. The internal state extends the configuration--memory factorization with recurrent relations and persistent corrections. Configuration and appearance form the observable path used for generation. A goal image supplies the desired configuration and appearance without requiring a target velocity or hidden memory. Scene declarations instantiate coordinates, physical relations, and action bounds through a common model constructor. A unified staged pipeline learns each scene's world model with shared objectives and update schedules; weights and statistics are learned separately for each scene.

This organization produces a strong deployment profile. The compact system includes the visual encoder, world model, flow generator, and deployed IDM in 6.54--6.59 million parameters, and reaches 98.43\% mean success across four environments and three independent training runs (\tabref{tab:compact}). On 250 long-horizon Cube-double tasks, CoFa-Plan Large completes 81.2\% of the tasks, compared with 22.0\% for our full-goal LeFlow adaptation~\cite{leflow2026}. Their median end-to-end latencies for a warmed first planning call are 53.22 and 51.86\,ms, respectively, on the same RTX 4090 (\tabref{tab:double}).

Our contributions connect the state representation to these action-level results:
\begin{itemize}
    \item \textbf{State factorization and unified world-model training.} We factor the predictive state into configuration, base hidden memory, recurrent relations, and persistent correction offsets, and generate paths in a complementary configuration--appearance space. FIRM-WM separates configuration from dynamic memory~\cite{firmwm2026}. \method\ writes corrected physical quantities back into the transition state and uses the predicted outcome of each action chunk to construct the next one. A common constructor and training schedule implement these operations across scenes.
    \item \textbf{Persistent physical state.} We integrate jointly corrected configuration, recurrent relations, and a carried dynamics offset into the next state. Fixed-weight rollouts with identical first-step outputs show that writeback-trained models rely on the corrected state for subsequent prediction. The matched-training PushT comparison separately estimates the effect of choosing the recurrent rule during training.
    \item \textbf{Action construction from predicted consequences.} LeFlow decodes actions between adjacent waypoints~\cite{leflow2026}. \method\ constructs the next action chunk from the state predicted to follow the preceding chunk. On shared Reacher paths, per-candidate success increased from 35.25\% to 88.25\%, a gain of 53 percentage points.
    \item \textbf{Compact and fast visual control.} Common learning rules support four visual-control environments and long-horizon Cube-double tasks, with explicit accounting for deployed parameters, task success, and end-to-end latency of the first planning call.
\end{itemize}

The article proceeds from state representation and physical correction to planner learning and deployment. Controlled prediction and shared-path execution separate the mechanisms from complete-system control, while supplementary Appendices~A--D provide implementation details and Appendices~E--H provide extended measurements.

\section{Related work}
\label{sec:related}
\paragraph*{World models for visual control.}
Embed to Control learns locally linear latent dynamics for control from images~\cite{watter2015e2c}; PlaNet learns latent dynamics for planning from pixels~\cite{hafner2019planet}. TD-MPC combines short-horizon latent planning with terminal-value estimation~\cite{hansen2022tdmpc}, while DreamerV3 and TD-MPC2 demonstrate broadly reusable world-model learning recipes~\cite{hafner2025dreamer,hansen2024tdmpc2}. DINOv2 learns transferable visual features through self-supervised training~\cite{oquab2024dinov2}; DINO-WM predicts its pretrained spatial patch features and optimizes action sequences toward goal-image features~\cite{zhou2025dinowm}. V-JEPA learns by masked video-feature prediction~\cite{bardes2024vjepa}, and V-JEPA~2 combines video pretraining with an action-conditioned predictor trained on robot interaction data for visual-goal planning~\cite{assran2025vjepa2}. Our setting combines offline physical supervision with an RGB-and-action deployment interface. Predefined \emph{scene declarations} specify state coordinates, physical relations, projection indices, and action bounds for the common model constructor.

\paragraph*{Predictive representations and temporal hierarchy.}
I-JEPA learns image representations by predicting target-block embeddings from a context block~\cite{assran2023ijepa}. LeWM learns an end-to-end joint-embedding predictive model for visual goal planning~\cite{lewm2026}. Sub-JEPA stabilizes this learning through Gaussian regularization in random orthogonal subspaces~\cite{zhao2026subjepa}, while H-JEPA learns latent spaces at different temporal scales and plans through predicted subgoals~\cite{zhang2026hjepa}. RC-aux, Temporal-Distance JEPA, and Fast LeWorldModel study planning-relevant representations and computational efficiency~\cite{rcaux2026,tdjepa2026,fastlewm2026}. \method\ links observable path generation to a recurrent physical state that carries corrections and predicted action consequences.

\paragraph*{Generative paths and executable actions.}
Trajectory Transformer models state--action--reward sequences and uses beam search for planning~\cite{janner2021trajectory}. Diffuser and flow matching establish generative approaches to trajectories and continuous transport~\cite{janner2022diffuser,lipman2023flow}. Rectified flow learns transport dynamics from straight interpolation paths, with reflow straightening the learned trajectories for coarse numerical integration~\cite{liu2023rectified}. Decision Diffuser generates conditional state trajectories and recovers actions through inverse dynamics~\cite{ajay2023decisiondiffuser}; Diffusion Policy directly models multimodal action sequences with conditional diffusion and receding-horizon control~\cite{chi2025diffusionpolicy}. Navigation World Models supports planning through action-conditioned visual prediction~\cite{bar2025nwm}. LeFlow connects latent path generation, inverse dynamics, and frozen-world-model ranking~\cite{leflow2026}; Representation World Model also studies executable plans in representation space~\cite{rwm2026}. \method\ places predicted state inside action construction: each decoded chunk changes the conditioning state for the next chunk. The shared-path experiment holds the path proposals fixed and compares decoders trained for their respective input rules.

\paragraph*{Physical structure and recurrent state.}
Interaction Networks and graph-network simulators model physical interactions through objects or particles and their relations~\cite{battaglia2016interaction,sanchezgonzalez2020gns}. Hamiltonian Neural Networks and Deep Lagrangian Networks embed Hamiltonian and Lagrangian mechanics in learned dynamics~\cite{greydanus2019hamiltonian,lutter2019delan}. LeHami learns action-conditioned Hamiltonian latent dynamics with symplectic integration~\cite{yalovetzky2026lehami}. PhyDNet separates physical dynamics from unknown factors, and PredRNN develops structured recurrent memory for predictive learning~\cite{leguen2020phydnet,wang2023predrnn}. FIRM-WM introduces the configuration--dynamic-memory factorization and physical auxiliary supervision, using task-specific frontends and training schedules~\cite{firmwm2026}. \method\ combines independently recurrent relations and persistent physical corrections with a configuration--appearance space for generative planning. Scene declarations instantiate common world-model construction rules, objectives, and training stages. Joint correction uses established weighted equality-constrained estimation~\cite{simon2002kalman}; its role here is to determine the state that subsequent prediction and decoding actually consume.

\section{Persistent state and executable planning}
\label{sec:method}
\begin{figure*}[t]
    \centering
    \includegraphics[width=\textwidth]{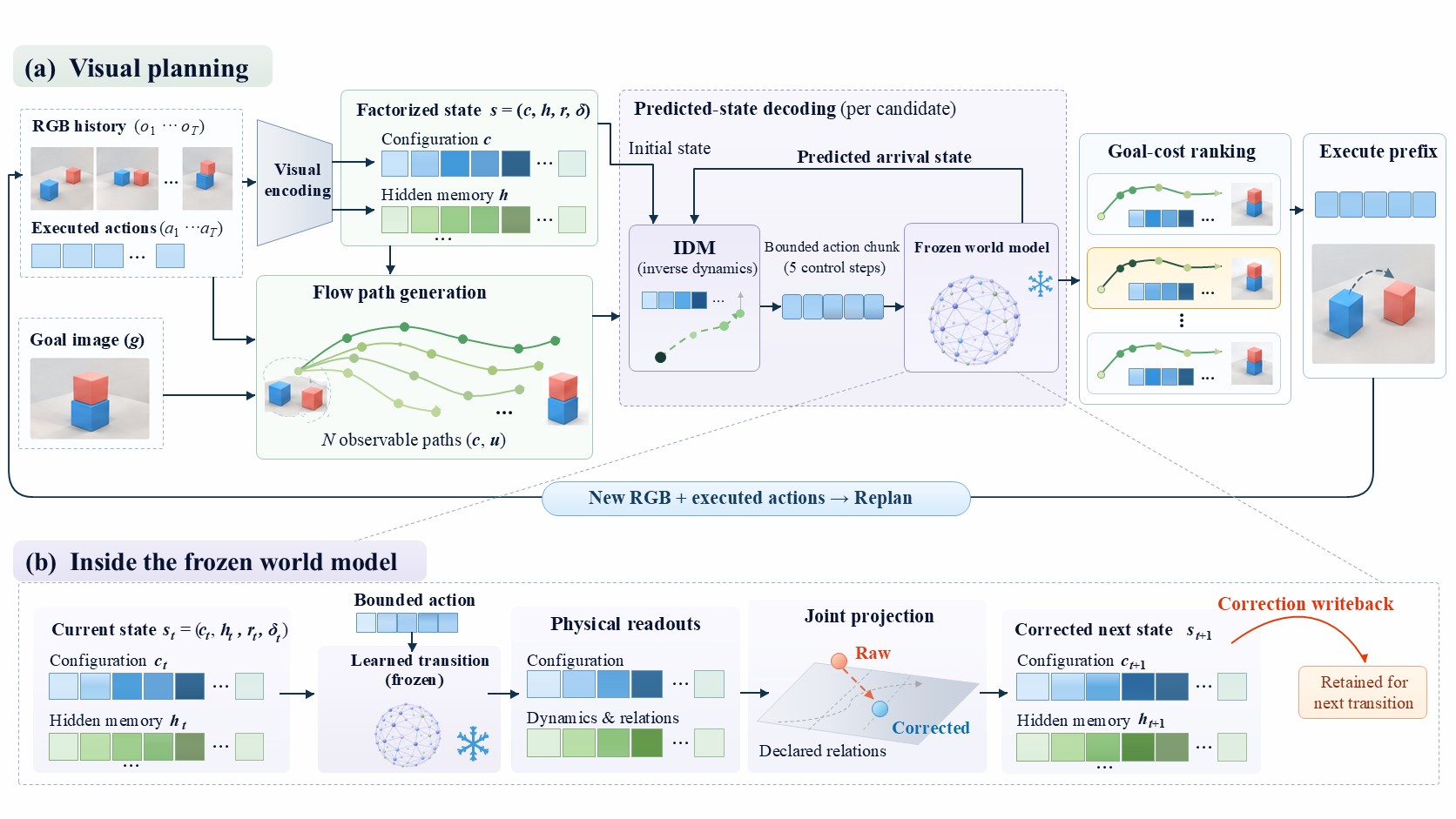}
    \caption{\textbf{The planning architecture of CoFa-Plan.} \textbf{(a) Visual planning.} RGB and action history initialize the factorized state. Flow proposes observable paths; predicted-state decoding alternates IDM action construction with frozen-world-model transitions. Candidates are ranked by predicted goal cost, and executed actions supply real feedback for replanning. \textbf{(b) Inside the world model.} Joint projection corrects physical readouts. Corrected configuration, relations, and a carried dynamics offset enter the next state; base hidden memory retains its learned update. A plan contains five chunks of five controls. In Cube-double, we execute the first five actions before replanning; this initial segment is the execution prefix. The four-scene benchmark executes all 25 actions before replanning.}
    \label{fig:architecture}
\end{figure*}

\subsection{Factorized state and planning representation}
Let $o_t$ denote an RGB observation and $a_t$ a chunk of five native control actions. One world-model step advances one chunk; a planning horizon has $H=5$ chunks. We use a factorized state $s_t$ for dynamics prediction and action decoding, and an observable representation $v_t$ for path generation:
\begin{equation}
    s_t=(c_t,h_t,r_t,\delta_t),\qquad v_t=(c_t,u_t).
    \label{eq:state}
\end{equation}
Configuration $c_t$ represents goal geometry. Hidden memory $h_t\in\R^{128}$ captures history-dependent dynamics; $r_t$ is an independently initialized and recurrent relation state; $\delta_t$ carries the dynamics correction. Appearance $u_t\in\R^{64}$ comes from spatially pooled visual tokens followed by PCA fitted on training data. The observable readout $G_\theta(s_t)$ preserves configuration and predicts appearance.

Position coordinates use residual transitions; periodic coordinates use sine--cosine pairs. Causal state initialization uses RGB frames from ten and five native control steps earlier and the current step (control offsets $(-10,-5,0)$), together with the two intervening executed-action chunks. Missing history uses repeated available images and zero actions in native units. Physical labels supervise training; planning receives RGB, the goal RGB, and executed actions. All normalizers, PCA, and projection statistics are fitted on the training split.

\subsection{Joint correction becomes the next state}
The next position and the predicted displacement describe the same motion. For a position coordinate, they should satisfy $x_{t+1}=x_t+d_{t+1}$, where $d_{t+1}$ spans five control steps; separate prediction channels can disagree about this identity. We jointly adjust the configuration, dynamics, and relation predictions to reconcile them, then store the corrections in the state used for the next prediction and action decoding.

The transition network predicts configuration $\widetilde c_{t+1}$, hidden memory $\widetilde h_{t+1}$, and normalized relations $\widetilde r_{t+1}$. The vector $d$ contains scene-specific physical quantities, such as five-control-step displacements in PushT and TwoRoom, or joint velocities in Reacher. A learned readout module, called the \emph{dynamics head}, maps $\widetilde h_{t+1}$ to estimates of these quantities. We denote its output after undoing training standardization by $d_{\mathrm{head},t+1}$; it contains neither the carried offset nor the current projection correction. Adding the carried correction gives
\begin{equation*}
 \widetilde d_{t+1}[\mathcal I_d]
 =d_{\mathrm{head},t+1}[\mathcal I_d]+\delta_t.
\end{equation*}
The next-step joint prediction is
\begin{equation}
 \widetilde y_{t+1}=
 \begin{bmatrix}
 \widetilde c_{t+1}[\mathcal I_c]\\
 \widetilde d_{t+1}[\mathcal I_d]\\
 \widetilde\rho_{t+1}[\mathcal I_\rho]
 \end{bmatrix},
 \label{eq:joint}
\end{equation}
Equation~\eqref{eq:joint} vertically concatenates selected configuration, dynamics, and relation predictions for joint correction. Here $\widetilde\rho_{t+1}=\mathcal N_\rho^{-1}(\widetilde r_{t+1})$ restores relations to their declared physical scales, such as object--end-effector relative positions in Cube. A tilde denotes a value before the current joint projection; $\widetilde d_{t+1}$ already includes the historical offset. The sets $\mathcal I_c$, $\mathcal I_d$, and $\mathcal I_\rho$ select the three groups of coordinates; $x[\mathcal I]$ extracts these components. 

Cube relations connect object, end-effector, and relative positions; Reacher reconciles two joint-velocity readouts. Periodic configuration pairs follow their geometric representation separately from affine projection.

The matrices $A$ and $B$ and offset $b$ encode the declared physical identities. Following the weighted equality-constrained projection of Simon and Chia~\cite{simon2002kalman}, we enforce these identities with the smallest adjustment measured in the $W^{-1}$ metric:
\begin{align}
 \zeta_{t+1}&=A\widetilde y_{t+1}+Bc_t+b,\nonumber\\
 K&=WA^\top(AWA^\top)^{-1},\nonumber\\
 y^+_{t+1}&=\widetilde y_{t+1}-K\zeta_{t+1}.
 \label{eq:projection}
\end{align}
Equation~\eqref{eq:projection} first measures violations of the declared identities through $\zeta_{t+1}$; a zero residual means that the selected predictions satisfy these identities. We estimate $W$ from the uncentered second moment of training prediction errors, applying diagonal shrinkage~\cite{schafer2005shrinkage} with a fixed intensity of 0.05 (Supplementary Section~B.2). This positive-definite matrix remains fixed after fitting and determines how correction is shared across coordinates. The gain $K$ is the closed-form solution of the minimum-change problem; it converts the residual into the joint adjustment $-K\zeta_{t+1}$ (Supplementary Section~B.3). During an imagined transition, this correction uses the current state, model predictions, declared identities, and fixed training statistics; it does not access future observations or ground-truth positions.

\paragraph*{Correction writeback.}
The corrected quantities become part of the next state. Partitioning $K$ by physical group gives
\begin{align*}
 c^+_{t+1}[\mathcal I_c]&=\widetilde c_{t+1}[\mathcal I_c]-K_c\zeta_{t+1},\\
 d^+_{t+1}[\mathcal I_d]&=\widetilde d_{t+1}[\mathcal I_d]-K_d\zeta_{t+1},\\
 \rho^+_{t+1}[\mathcal I_\rho]&=\widetilde\rho_{t+1}[\mathcal I_\rho]-K_\rho\zeta_{t+1},\\
 \delta_{t+1}&=d^+_{t+1}[\mathcal I_d]-d_{\mathrm{head},t+1}[\mathcal I_d]\\
              &=\delta_t-K_d\zeta_{t+1}.
\end{align*}
The state stored for the next transition is
\begin{equation*}
 s^+_{t+1}=(c^+_{t+1},\widetilde h_{t+1},
              \mathcal N_\rho(\rho^+_{t+1}),\delta_{t+1}).
\end{equation*}
Unselected coordinates retain their predictions before projection. The base hidden memory also retains its learned update, $h_{t+1}=\widetilde h_{t+1}$. Corrected configuration and relations enter the next transition, while the carried offset enters subsequent dynamics readouts and projection. In particular, reading the stored state gives $d_{\mathrm{head},t+1}[\mathcal I_d]+\delta_{t+1}=d^+_{t+1}[\mathcal I_d]$. The full state conditions the IDM. At a real observation update, the current image supplies configuration, the prediction prior and configuration innovation update history features, and history initialization rebuilds memory with $\delta=0$.

\paragraph*{Weighted projection and its error.}
The projection's effect on current prediction error can be separated from the subsequent effect of storing the corrected state. Write $\|z\|_Q^2=z^\top Qz$. Let $y^\star,c^\star$ be reference coordinates used only for analysis, $e=\widetilde y-y^\star$ the joint prediction error before projection, $e_c=c_t-c^\star$ the current-configuration error, and $\xi=Ay^\star+Bc^\star+b$ the reference constraint residual.

\begin{proposition}[Weighted projection error]
For fixed $W\succ0$ and full-row-rank $A$, set $S=AWA^\top$ and $q=Be_c+\xi$. Equation~\eqref{eq:projection} uniquely minimizes $\frac12\|y-\widetilde y\|_{W^{-1}}^2$ subject to $Ay+Bc_t+b=0$, and its error satisfies
\begin{align}
 \|y^+-y^\star\|_{W^{-1}}^2
 ={}&\|e\|_{W^{-1}}^2-\|Ae\|_{S^{-1}}^2\nonumber\\
 &+\|Be_c+\xi\|_{S^{-1}}^2.
 \label{eq:projection-error}
\end{align}
\end{proposition}
Equation~\eqref{eq:projection-error} is an identity between scalar squared weighted errors. Projection removes the constraint-direction term $\|Ae\|_{S^{-1}}^2$ and adds the joint contribution $\|Be_c+\xi\|_{S^{-1}}^2$ of current-configuration error and reference constraint mismatch, including their interaction. The weighted error decreases precisely when the removed term exceeds this contribution. When $q=0$, as with exact current configuration and an exact reference identity, the weighted error cannot increase. This characterizes the selected affine projection in its fitted metric; the writeback experiment evaluates the resulting multi-step position predictions.

The proof of Proposition~1 is given in Section~B.3 of the supplementary material.

\subsection{Flow path generation and action decoding}
\paragraph*{Observable path generation.}
A conditional flow model generates paths in $v=(c,u)$ space. For local image goals, the start and 25-control-step goal are fixed endpoints and four interior points are generated. For Cube-double, the full task goal is an independent condition and all five local future points are generated. This makes a 25-step plan progressing toward a goal maintained across many planning cycles.

Let $X_1$ be a normalized data path, $X_0$ standard Gaussian noise, $\tau\sim\mathcal U[0,1]$, and $X_\tau=(1-\tau)X_0+\tau X_1$. With condition $\chi=(\bar s_0,\bar v_0,\bar v_g)$, flow matching minimizes
\begin{equation}
 \mathcal L_{\mathrm{FM}}=
 \E\big[\|V_\psi(X_\tau,\tau\mid\chi)
                     -(X_1-X_0)\|^2_{\mathrm{split}}\big].
 \label{eq:flow}
\end{equation}
The split norm averages configuration and appearance errors separately and gives the two groups equal weight. Sixteen Euler steps produce $N$ candidate paths in parallel. The current dynamic state conditions generation even though the output path itself contains observable configuration and appearance. A fixed full goal can therefore guide successive local path proposals as real feedback changes the state.

\paragraph*{Predicted-state decoding.}
The IDM conditions on the current internal state, its observable readout, the next desired point, and their observable difference. It predicts four Gaussian action modes: each component has a selection probability, a mean five-action chunk, and a learned scale. This mixture can represent distinct action alternatives for the same desired transition, allowing different solutions to occupy separate components. This addresses the ambiguity of inverse dynamics, where averaging distinct valid action chunks can produce a chunk that fails to realize the desired transition. Deployment samples a component according to its probability and uses its mean action chunk, restores native action units, applies action bounds, and renormalizes the bounded action for the world model. For candidate $i$, initialize $\widehat s_0=s_0$ and alternate
\begin{align}
 v_k^{\mathrm{cur}}&=
 \begin{cases}v_0,&k=0,\\G_\theta(\widehat s_k),&k>0,\end{cases}\nonumber\\
 a_k&=\operatorname{Bound}\big(
   \operatorname{IDM}_\omega(\widehat s_k,v_k^{\mathrm{cur}},v^\star_{k+1})\big),\nonumber\\
 \widehat s_{k+1}&=F_\theta(\widehat s_k,a_k),\qquad k=0,\ldots,H-1.
 \label{eq:decode}
\end{align}
Here $F_\theta$ includes physical projection and writeback. A waypoint expresses the next intention; the predicted arrival state supplies the current condition. Complete candidates are ranked by
\begin{equation}
 J^{(i)}=d_{\mathcal C}(\widehat c_H^{(i)},c_g),
 \qquad i^\star=\argmin_i J^{(i)},
 \label{eq:rank}
\end{equation}
using the scene's configuration cost. The selected prefix is executed, success is checked at each native control step, and new observations start the next cycle. Figure~\ref{fig:architecture} distinguishes the predicted feedback within a candidate from real feedback after execution.

\section{Learning and deployment}
\label{sec:learning}
\subsection{Staged state and planner learning}
All scenes share the same staged world-model training pipeline and loss weights, with independently learned weights and statistics. Visual learning, base dynamics learning, and joint dynamics--observation learning each use 10,000 updates. The visual stage fits the image encoder and image-to-configuration readout using $\mathcal L_{\mathrm{vis}}$ (Supplementary Section~C.1); these components are then frozen for dynamics learning. After base dynamics training, we fit the projection gain and hold it fixed throughout joint world-model training. At each transition, the model carries the corrected configuration, relations, and dynamics offset into the next prediction. The joint world-model objective is
\begin{align}
 \mathcal L_{\mathrm{WM}}={}&\tfrac12(\mathcal L_{\mathrm{open}}+\mathcal L_{\mathrm{corr}})
       +0.1\mathcal L_{\mathrm{rec}}\nonumber\\
       &+0.5\mathcal L_c+0.5\mathcal L_d+0.25\mathcal L_r.
 \label{eq:wmloss}
\end{align}
The terms $\mathcal L_{\mathrm{open}}$, $\mathcal L_{\mathrm{corr}}$, and $\mathcal L_{\mathrm{rec}}$ average the same observable error $E_{\mathrm{obs}}$ in Eq.~\eqref{eq:obs-error} over uninterrupted predictions along recorded actions, predictions with intervening real-observation updates, and current-state reconstructions, respectively. This error combines configuration and appearance with group weights $1:0.1$. The separate physical losses supervise configuration, dynamics, and relations using recorded physical labels. Supplementary Section~C.1 gives the explicit temporal averages.

The frozen world model then supports ten epochs of flow and IDM training. The IDM uses action-dimension-normalized mixture negative log likelihood plus $0.1$ times a consequence-consistency loss. For predicted-state decoding, training states come from frozen-model rollouts along recorded actions; target waypoints come from encoded data paths. Consistency averages next-observation error over mode means weighted by their probabilities; gradients pass through the frozen model to the IDM. Each decoding rule receives independently matched IDM training: adjacent-path decoding uses consecutive desired points and fixed initial memory, while predicted-state decoding uses the evolving state. Deployment retains the predicted-state branch. The four-layer flow model and three-layer IDM use width 256 in compact and 512 in Large. AdamW uses learning rate and weight decay $10^{-4}$, batch size 128, FP32, and gradient-norm clipping at 1.0. Final-epoch checkpoints are evaluated. Supplementary Appendix~C supplies the complete objectives, architecture, and training-data statistics; Appendix~D specifies history and task construction.

\subsection{Action likelihood and consequence consistency}
We train the IDM to model recorded action chunks and to make their predicted consequences agree with the next observed state. The action-likelihood term fits the recorded actions; the consequence-consistency term evaluates the IDM's proposed actions through the frozen world model.

Several action chunks can correspond to a desired transition. Each IDM represents this conditional action distribution with four Gaussian components, following the mixture-density formulation~\cite{bishop1994mixture}:

\begin{equation}
\begin{aligned}
p_\omega(a\mid s,v,v^+)
&=\sum_{j=1}^4\pi_j\mathcal N(a;\mu_j,\operatorname{diag}(\sigma_j^2)),\\
\mathcal L_{\mathrm{IDM}}
&=-\mathbb E\log p_\omega(a\mid s,v,v^+)/d_a.
\end{aligned}
\label{journal_idm_loss}
\end{equation}
Each mean $\mu_j$ represents five consecutive control actions, and $\pi_j$ is the corresponding component weight. Training minimizes negative log likelihood, normalized by the action dimension $d_a$. Component weights and means depend on the input; scales are shared across inputs and learned per component and action dimension. The predicted-state decoder's training current state comes from the frozen model along recorded actions. The adjacent-path decoder uses consecutive recorded observables with fixed initial memory; at evaluation these observables are replaced by consecutive generated waypoints.

Consequence consistency evaluates where the proposed action chunks lead. Each component mean is passed through the frozen world model, and its predicted observable readout is compared with the next observation encoded from the recorded trajectory. We use the same observable error as in world-model prediction and reconstruction:
\begin{equation}
\begin{split}
E_{\mathrm{obs}}(\widehat v,v)={}&\operatorname{mean}[((\widehat c-c)/\sigma_c)^2]\\
&+0.1\operatorname{mean}[((\widehat u-u)/\sigma_u)^2].
\end{split}
\label{eq:obs-error}
\end{equation}
Here $v=(c,u)$ is the image-encoded target, and $\sigma_c,\sigma_u$ are fixed training scales. The separate physical configuration loss in Eq.~\eqref{eq:wmloss} uses recorded physical labels.

At a sampled action boundary, the predicted-state ($\mathrm{pred}$) and adjacent-path ($\mathrm{adj}$) decoders evaluate their component means from the same replayed state $\widehat s_k^{\mathrm{data}}$. Their consistency losses weight each predicted consequence error by its component probability:
\begin{equation}
\begin{aligned}
\widehat v_{k+1,j}^{q}
&=G_\theta(F_\theta(\widehat s_k^{\mathrm{data}},\mu_{k,j}^{q})),\\
\mathcal L_{\mathrm{cons}}^{q}
&=\mathbb E_k\!\left[\sum_{j=1}^4\pi_{k,j}^{q}
E_{\mathrm{obs}}(\widehat v_{k+1,j}^{q},v_{k+1}^{\mathrm{data}})\right],\\
q&\in\{\mathrm{pred},\mathrm{adj}\}.
\end{aligned}
\label{journal_consistency_loss}
\end{equation}
The full planner-training objective is
\begin{equation}
\mathcal L_{\mathrm{planner}}=\mathcal L_{\mathrm{FM}}
+\sum_q\big(\mathcal L_{\mathrm{IDM}}^q+0.1\mathcal L_{\mathrm{cons}}^q\big).
\label{journal_planner_loss}
\end{equation}
The consistency gradient passes through the frozen world model to the corresponding independently parameterized IDM. Flow receives its velocity-matching gradient. Deployment keeps the predicted-state IDM. Training consistency evaluates normalized component means; deployment samples a component according to its weight, uses its mean, restores environment units, clips to native bounds, and renormalizes for prediction.

\subsection{Data construction and normalization}
Each path window receives five full-history and five cold-start initializations over ten epochs. The four-scene world-model caches contain 16,384 training and 512 validation windows per environment. The planner traverses all valid training paths: 1,533,896 in Cube, 1,548,860 in Reacher, 1,631,697 in PushT, and 570,886 in TwoRoom per epoch. Complete trajectories are assigned to a single split. Benchmark source trajectories are excluded before the remaining data are divided into training and validation.

Appearance PCA uses 4,096 training windows. State statistics use 2,048 windows with six states per window; the state standard-deviation floor is 0.05. Five future errors per window provide the 10,240 samples used to fit physical projection. Planner normalization is fitted separately to full-path training windows with equal full-history and cold-start contributions. These quantities remain fixed during evaluation. Cube-double uses 65,536 world-model training windows and 966,195 planner windows per epoch; its full goal is an independent condition instead of an endpoint fixed at control 25.

\subsection{Closed-loop execution}
The first planning call initializes state from real images and executed actions. Later planning calls use new RGB observations together with the predicted prior aligned to that control boundary. Configuration comes from the observed image, history features receive a prior-conditioned update, and memory reconstruction resets the correction offset. This real-observation update is separate from the writeback inside an imagined trajectory. Algorithmic steps are given in Table~\ref{journal_algorithm}.
\begin{table}[t]
\caption{Deployment algorithm: history-conditioned generative control.}
\label{journal_algorithm}
\small
\begin{minipage}{\columnwidth}
\hrule\medskip
\textbf{Inputs:} recorded start, goal RGB, available history, candidate count $N$, control budget $B_{\mathrm{ctrl}}$, and execution prefix $K_{\mathrm{exec}}$.
\begin{enumerate}
\item Restore the recorded start, initialize history, and encode the goal.
\item While the goal is unreached and budget remains, initialize or update $s_0$ from real history and the predicted prior.
\item Sample $N$ observable paths with 16 Euler steps.
\item For every path in parallel, set $\widehat s_0^{(i)}=s_0$. For $j=0,\ldots,4$, read the current observable, decode toward $v_{j+1}^{\star(i)}$, sample a mode and take its mean, restore units, clip bounds, and renormalize. Advance $\widehat s_{j+1}^{(i)}=F_\theta(\widehat s_j^{(i)},a_j^{(i)})$.
\item Score each predicted terminal configuration against the goal and select the minimum-score candidate.
\item Execute up to $K_{\mathrm{exec}}$ controls, checking success after every step. Record actual actions and new RGB, update the remaining budget, and return to step 2.
\end{enumerate}
\hrule
\end{minipage}
\end{table}

\begin{table*}[t]
 \centering
 \caption{\textbf{Four-environment benchmark comparison.} Success rates are in percent. Published results retain the source protocols and reported standard deviations; $\dagger$ denotes a point estimate without a reported SD. For CoFa-Plan, mean $\pm$ sample SD is computed over five evaluation seeds (42--46), each with 50 tasks, using one frozen training run. Both configurations share the world model and use 64 candidates, 16 flow steps, 25-control replanning, and a 50-control budget. Training-run variability is reported separately in \tabref{tab:compact}. The PSG-JEPA Cube result uses full demonstration data and a GC-IDM planner trained for 100 epochs.}
 \label{tab:benchmark}
 \small
 \setlength{\tabcolsep}{7pt}
 \begin{tabular}{lcccc}
 \toprule
 Method & Cube & Reacher & PushT & TwoRoom\\
 \midrule
 LeWM$^{\dagger}$~\cite{lewm2026,fastlewm2026} & $74.00$ & $86.00$ & $96.00$ & $87.00$\\
 RC-aux~\cite{rcaux2026} & $76.00\pm7.50$ & $87.20\pm6.40$ & $90.80\pm3.30$ & $98.00\pm1.40$\\
 Temporal-Distance-JEPA~\cite{tdjepa2026} & $82.20\pm2.90$ & $97.00\pm2.40$ & $86.00\pm4.20$ & $\mathbf{100.00\pm0.00}$\\
 Fast-LeWM + SC$^{\dagger}$~\cite{fastlewm2026} & $82.00$ & $90.00$ & $\mathbf{98.00}$ & $98.00$\\
 LeFlow~\cite{leflow2026} & $\mathbf{100.00\pm0.00}$ & $86.80\pm4.80$ & $95.20\pm3.00$ & $\mathbf{100.00\pm0.00}$\\
 RWM~\cite{rwm2026} & $\mathbf{100.00\pm0.00}$ & $97.89\pm0.19$ & $95.44\pm0.69$ & $99.67\pm0.00$\\
 FIRM-WM\textsuperscript{\textdaggerdbl}~\cite{firmwm2026} & $88.00\pm3.00$ & $92.70\pm2.10$ & $75.70\pm4.70$ & $99.00\pm1.00$\\
 PSG-JEPA\textsuperscript{\textdaggerdbl}~\cite{yan2026psgjepa} & $98.70\pm1.20$ & \textemdash & \textemdash & \textemdash\\
 \midrule
 \method\ Compact (256)\textsuperscript{\textdaggerdbl} & $\mathbf{100.00\pm0.00}$ & $99.60\pm0.89$ & $95.60\pm2.61$ & $\mathbf{100.00\pm0.00}$\\
 \method\ Large (512)\textsuperscript{\textdaggerdbl} & $\mathbf{100.00\pm0.00}$ & $\mathbf{100.00\pm0.00}$ & $97.20\pm1.79$ & $\mathbf{100.00\pm0.00}$\\
 \bottomrule
 \end{tabular}
 \par\smallskip
 \begin{minipage}{0.98\textwidth}\footnotesize
 Published SDs describe evaluation runs for RC-aux, Temporal-Distance-JEPA, and LeFlow, training runs for RWM and FIRM-WM, and planner seeds for PSG-JEPA. Training supervision, task sampling, and planning budgets follow each source. \textsuperscript{\textdaggerdbl} indicates confirmed use of physical-state labels to train the model used for planning. Widths 256 and 512 specify the Flow/IDM hidden size. Bold indicates the highest reported mean in each scene.
 \end{minipage}
\end{table*}

\begin{table}[t]
 \centering
 \caption{\textbf{Compact deployment across four environments.} We evaluate compact \method\ on four environments also studied in LeWM~\cite{lewm2026}. In (a), success is mean $\pm$ sample SD over three independent training runs on 250 fixed tasks per scene. Parameters include the encoder, world model, Flow, and deployed IDM. We report the median latency of the first planning call on an RTX 3060 Laptop GPU.}
 \label{tab:compact}
 \small
 \textit{(a) Three independent training runs}\par\smallskip
 \begin{tabular}{lrrr}
 \toprule
 Environment & Success (\%) & Params (M) & ms\\
 \midrule
 Cube & $100.00\pm0.00$ & 6.587 & 100.57\\
 Reacher & $99.47\pm0.23$ & 6.551 & 52.67\\
 PushT & $94.27\pm1.40$ & 6.573 & 73.02\\
 TwoRoom & $100.00\pm0.00$ & 6.540 & 61.33\\
 \midrule
 Four-scene mean & $\mathbf{98.43\pm0.40}$ & &\\
 \bottomrule
 \end{tabular}
 \par\medskip
 \textit{(b) Memory comparison on the same 250 tasks per scene}\par\smallskip
 {\begin{tabular}{lrr}
 \toprule
 Scene & First 25 controls & Final 50 controls\\
 \midrule
 Cube & 100.0 / 100.0 & 100.0 / 100.0\\
 Reacher & 95.2 / 88.4 & 99.6 / 100.0\\
 PushT & 94.4 / 94.0 & 95.6 / 94.4\\
 TwoRoom & 100.0 / 99.6 & 100.0 / 100.0\\
 \midrule
 Four-scene mean & 97.4 / 95.5 & 98.8 / 98.6\\
 \bottomrule
 \end{tabular}}
 \par\smallskip\begin{minipage}{0.98\columnwidth}\footnotesize
 Entries in (b) give success (\%) for structured / plain memory. Each scene uses one matched training initialization and a Flow/IDM planner trained for each world model.
 \end{minipage}
\end{table}

\section{Experimental protocol}
\label{sec:protocol}
\paragraph*{Four-scene compact-control benchmark.}
Cube, Reacher, PushT, and TwoRoom each contain 250 fixed tasks: 50 for each evaluation seed 42--46. Tasks restore a recorded state at index $k$ and use the image at $k+25$ as the goal. The benchmark is disjoint from training trajectories and was used during method development. Each planning call generates and executes 25 controls, with a 50-control episode budget. The main setting uses 64 paths and 16 flow steps. Three independent training seeds evaluate training repeatability on this common task set.

The original Reacher tasks come from LeWM's released random-policy trajectories~\cite{lewm2026}. The recorded actions are consistent with uniform sampling in each joint. After freezing both world models and their planners, we collected 250 new trajectories in the same simulator with independent resets and independent uniform joint-action draws on $[-1,1]$. We took one task from each trajectory, matching the start-time distribution and 25-control goal offset of the original benchmark. Both planners used the same history, candidate budget, and replanning schedule. First-plan completion was the primary outcome, evaluated with a two-sided exact McNemar test. We report paired bootstrap intervals for the estimated difference in success rates.

\paragraph*{Cube-double long-horizon control.}
The dataset has 10,000 trajectories and 1,494,313 frames, split by complete trajectory into 8,000 training, 1,000 validation, and 1,000 test trajectories. A fixed set of 250 tasks from 211 test trajectories covers co-directional transport, opposite-direction transport, swapping, and stacking. Each task directly restores its recorded start and retains the full two-object goal. CoFa uses available prior RGB and action history; baselines retain their native state interfaces. Each plan spans 25 controls and executes five, for a maximum of 500 controls. Success requires both blocks to lie within 0.04\,m of their respective targets at the same control step. Both $N=128$ and $N=256$ configurations are reported.

\paragraph*{Timing and statistical units}
Model inference runs on the GPU in FP32, with one task per planning call: an RTX 3060 Laptop GPU for the four-scene benchmark and an RTX 4090 for Cube-double. We measure wall-clock latency of a warmed first planning call from ready CPU inputs to returned CPU actions, including encoding, state initialization, candidate generation or search, action decoding, and ranking. Each configuration uses five fixed inputs, with two warm-up planning calls followed by five timed planning calls per input. We report median and P90 planning latency across these 25 calls. For Cube-double, generative planners use $N=128$ or $256$ candidate paths per planning call; CEM evaluates $N$ action sequences per iteration. CUDA synchronization bounds each timed call. Model loading, simulator-state restoration, rendering, simulator execution, and logging occur outside the timing interval. Training variability uses sample SD across the three learned models. Mechanism intervals use paired cluster bootstrap: source trajectories for writeback and starts for shared-path execution. Supplementary Table~S13 reports all four-scene planning configurations; Table~\ref{tab:double} reports the Cube-double results. Supplementary Appendix~F details the timing protocols. Section~E.4 reports all five Cube-double writeback horizons (Table~S8 and Fig.~S2), and Section~G.3 gives task-family success counts (Table~S17).

\section{Results}
\label{sec:results}
\subsection{High success within a 6.6M-parameter deployment}

Table~\ref{tab:benchmark} compares the original compact and Large configurations with seven published methods on Cube, Reacher, PushT, and TwoRoom. Both configurations complete all Cube and TwoRoom tasks; Large additionally completes all Reacher tasks and reaches 97.2\% on PushT. This benchmark comparison complements the independent-training and deployment measurements below.

Table~\ref{tab:compact} shows that the compact configuration couples high completion with a small complete deployment. The three training runs achieve 98.8\%, 98.0\%, and 98.5\% overall success. Cube and TwoRoom complete all 250 tasks in every run. Parameter counts range from 6,539,937 to 6,587,475, approximately 61\% below the Large configuration, with the same world model and state--action computation.  These results establish the compact configuration as a practical deployment point; the Large planner provides additional capacity for the multi-object task below.

The clearest first-plan gain appeared on Reacher (Table~\ref{tab:compact}(b)). The factorized model had lower 25-control-step prediction error for configuration and dynamics (standardized joint MSE of 0.000761 versus 0.001275). Its planner completed 238 of 250 tasks on the first plan, compared with 221 for plain memory. The paired difference on this secondary outcome was 6.8 percentage points (95\% interval 2.8 to 11.1). After one replanning opportunity, the two systems completed 249 and 250 Reacher tasks, respectively. Across all four scenes, final success averaged 98.8\% and 98.6\%. Supplementary Table~S12 reports the corresponding CEM results.

On 250 held-out Reacher tasks, the structured-memory system completed 234 tasks on the first plan, compared with 222 for plain memory (93.6\% versus 88.8\%). Of the 36 tasks on which first-plan outcomes differed, 24 favored structured memory and 12 favored plain memory (two-sided exact McNemar $p=0.065$). After one replanning opportunity, both systems had completed 248 tasks (99.2\%). Supplementary Table~S12(b) gives the paired intervals.

\subsection{Long-horizon control with low planning latency}
All systems face the same 250 Cube-double tasks, restored physical starts, complete two-object goals, success criterion, and 500-control execution budget. Each predicts 25 controls and executes the first five actions before replanning. The complete goal remains fixed across planning calls. Each system retains its learned representation, training supervision, and native observation interface; CoFa uses the available RGB and executed-action history. LeWM uses its own world model with 30 CEM iterations and 30 elites. Its $N=128$ or $256$ candidates are action sequences sampled per iteration, whereas generative planners produce $N$ paths per planning call using 16 flow steps. LeWM retains its original architecture and loss, with optimizer-update learning-rate scheduling and training-only Batch Normalization calibration. Full-goal LeFlow uses this trained backbone with complete-goal conditioning and five local future targets.

\begin{table*}[!t]
 \centering
 \caption{\textbf{Cube-double: complete-system success and planning latency.} Every row uses the same 250 tasks, a 25-control prediction horizon, a five-control execution prefix, and a 500-control budget. LeWM uses its own world model and CEM with 30 iterations and 30 elites; $N$ is the number of candidates per iteration. Generative systems use $N$ paths per planning call with 16 flow steps. LeFlow uses our full-goal adaptation. Median and P90 latency summarize 25 warmed first planning calls in FP32 with single-task batches on the same RTX 4090, measured end to end from CPU input to CPU action output. Each system retains its learned representation, supervision, and state interface.}
 \label{tab:double}
 \small
 \begin{tabular}{lrrrrrr}
 \toprule
 & \multicolumn{3}{c}{$N=128$} & \multicolumn{3}{c}{$N=256$}\\
 \cmidrule(lr){2-4}\cmidrule(lr){5-7}
 System & Success & Median (ms) & P90 (ms) & Success & Median (ms) & P90 (ms)\\
 \midrule
 LeWM (CEM)~\cite{lewm2026} & 29/250 (11.6\%) & 774.53 & 803.06 & 31/250 (12.4\%) & 773.74 & 789.24\\
 LeFlow (full-goal)~\cite{leflow2026} & 55/250 (22.0\%) & 51.86 & 57.32 & 53/250 (21.2\%) & 60.16 & 65.35\\
 \method\ compact & 164/250 (65.6\%) & 72.43 & 75.90 & 163/250 (65.2\%) & 70.81 & 71.26\\
 \method\ Large & \textbf{203/250 (81.2\%)} & 53.22 & 71.88 & \textbf{199/250 (79.6\%)} & 69.17 & 70.19\\
 \bottomrule
 \end{tabular}
\end{table*}

Table~\ref{tab:double} shows that Large completes 203 of 250 tasks with 128 paths, a 59.2-percentage-point increase over full-goal LeFlow at similar planning latency. Its median end-to-end latency of a warmed first planning call is 53.22\,ms, compared with 774.53\,ms for LeWM--CEM, a 14.55-fold speedup for this planning-call measurement. Success increases from 11.6\% to 81.2\%. With 256 paths, Large reaches 79.6\% success and an 11.19-fold speedup under the same timing protocol.

Doubling LeWM's samples per CEM iteration raises success from 11.6\% to 12.4\%. This increase leaves the system-level gap largely unchanged. H-JEPA~\cite{zhang2026hjepa} reports that hierarchical planning improves on flat LeWM in manipulation tasks and that distances to the final goal can stall or increase along expert trajectories, whereas intermediate-subgoal costs track progress more consistently. This supports a possible explanation for Table~\ref{tab:double}: increasing CEM samples expands the search but does not by itself make the learned goal cost more informative or decompose the long task into intermediate objectives. The full-goal LeFlow adaptation uses the same LeWM world model and reaches 22.0\% and 21.2\% at the two budgets, showing the effect of changing the path-generation and action-construction pipeline within that representation. Within CoFa, Large raises success over compact by 15.6 and 14.4 percentage points while sharing the world model. These comparisons separate changes to the planning pipeline and planner capacity from the complete-system comparison. Section~\ref{sec:planning_cost} further compares Flow/IDM and CEM using the same CoFa world models on the four-scene benchmark.

Progress extends well beyond a single prediction horizon. Of the 203 successful Large/$N=128$ tasks, 149 first succeed after control 25, 101 after control 50, and 44 after control 100. The four task families contribute 39/39, 30/33, 82/94, and 52/84 successes. Successive local plans use real feedback while pursuing the unchanged complete goal. Supplementary Section~G.2 details baseline training, normalization calibration, and goal adaptation; Section~G.3 reports task-family outcomes (Table~S17).

\subsection{Joint projection reconciles current predictions}
\begin{figure*}[!t]
 \centering
 \includegraphics[width=.90\textwidth]{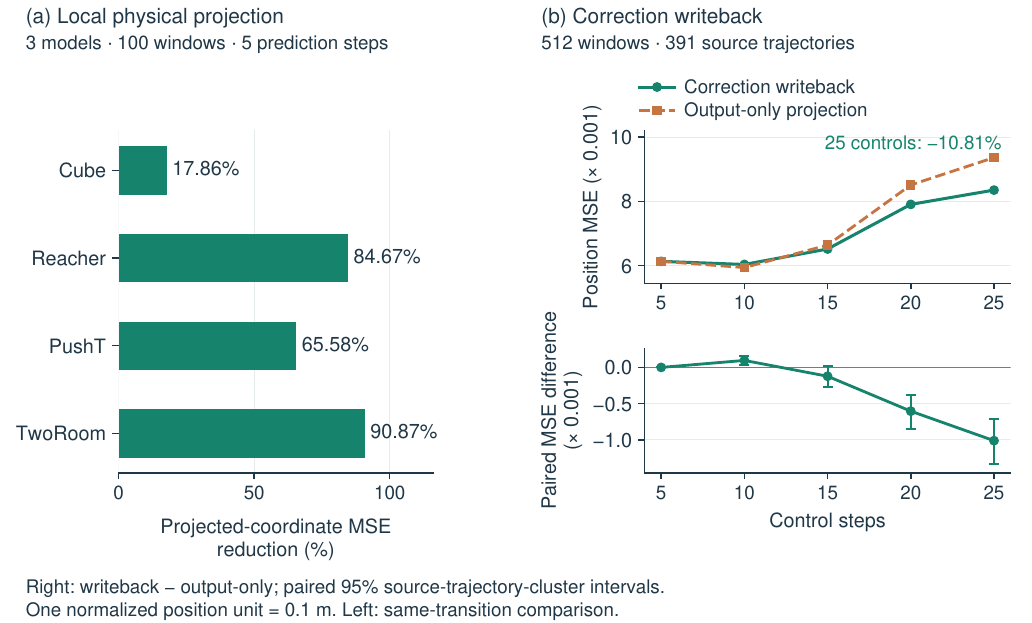}
 \caption{\textbf{Physical correction has an immediate effect and a recurrent effect.} Left: joint MSE over projected coordinates decreases in all four environments, averaging MSE over three frozen training models before computing each reduction. Each model uses 100 validation windows and five prediction steps. Right: a fixed-weight intervention compares writeback with output-only projection in one frozen Cube-double world model using all 512 validation windows from 391 source trajectories. Weights, initial history, recorded actions, and current-output projection are shared; first-chunk outputs are bitwise identical. Curves retain all five horizons. Differences and pointwise 95\% cluster intervals use six normalized object-position coordinates, with one coordinate unit equal to 0.1\,m.}
 \label{fig:physical}
\end{figure*}

For the same model transition, joint projection reduces normalized MSE over the participating coordinates by 17.86\% in Cube, 84.67\% in Reacher, 65.58\% in PushT, and 90.87\% in TwoRoom (\figref{fig:physical}, left). Each scene uses three trained models and 100 validation windows with five prediction steps. These paired readouts measure the immediate effect of reconciling the physical predictions. The scene declarations specify the projected coordinates; Reacher's periodic configuration follows its separate geometric update. Supplementary Section~E.3 reports every physical readout group, paired intervals, and the weighted-error decomposition (Tables~S5--S7 and Fig.~S1).

\subsection{How correction writeback affects multi-step prediction}
For each of three PushT training seeds, we start two models from the same checkpoint and fit them on the same sequence of training windows. Both models project their current predictions. The writeback model stores corrected configuration and relations and carries the dynamics correction offset. The output-only model stores configuration and relations before projection and sets the offset to zero. We evaluate each trained model under both rollout rules (Table~\ref{tab:pusht_writeback}).

Our primary outcome is the mean squared error in the block's two-dimensional position at control step 25. We divide each coordinate error by its training-set scale before squaring. For each window, all models use the same three images and two executed action chunks for initialization, then follow the recorded actions for five macro-steps. All three model pairs use the same 512 validation windows from 391 source episodes. We average windows within each episode, then weight episodes and model pairs equally.

\par\smallskip\noindent\begin{minipage}{\columnwidth}
\makeatletter\def\@captype{table}\makeatother
\centering\small
\caption{PushT block-position MSE at control step 25. Bold entries use the training rule at rollout.}
\label{tab:pusht_writeback}
{\begin{tabular}{lrr}
\toprule
 & \multicolumn{2}{c}{Rollout rule}\\
\cmidrule(lr){2-3}
Training rule & Writeback & Output-only\\
\midrule
Writeback & \textbf{0.03607} & 0.67061\\
Output-only & 0.03856 & \textbf{0.03790}\\
\bottomrule
\end{tabular}}
\end{minipage}\par\smallskip

When each model used its training rule at rollout, mean object-position MSE at control step 25 was 0.03607 with writeback and 0.03790 with output-only correction. The paired difference was $-0.00183$, with a 95\% source-episode bootstrap interval of $[-0.00627,\,0.00259]$. The larger effect appeared when we changed the rollout rule after training. For models trained with writeback, withholding the corrected state from the next transition raised MSE from 0.03607 to 0.67061, even though both branches produced identical first-step outputs.

The matched-training relative reduction was 4.84\% (paired 95\% interval $-8.18\%$ to $15.44\%$). The 94.62\% reduction under the fixed-weight intervention measures sensitivity to the rollout rule in models trained with writeback. Supplementary Appendix~H gives the results by training seed and prediction horizon.

\paragraph*{Cube-double: the temporal profile of writeback.}
We evaluated one frozen Cube-double world model under both rollout rules, using all 512 validation windows from 391 source trajectories. Both branches retain native current-output projection, follow identical recorded actions, and produce identical first-chunk outputs. This checkpoint is fixed separately from the model used for long-horizon control.

At control 25, writeback lowers position MSE from 0.0093634 to 0.0083514, a 10.81\% reduction. The paired difference is $-0.0010120$, with a 95\% trajectory-cluster interval of $[-0.0013406,-0.0007063]$. Figure~\ref{fig:physical} (right) retains all five horizons. Writeback has higher error at control 10, the control-15 difference has an interval crossing zero, and the control-20 and control-25 differences favor writeback. The supplementary all-horizon table retains the complete values and pointwise intervals (Table~S8). These results measure the temporal effect of correction persistence under the two scenes' respective checkpoints, position scales, and recorded trajectories.

\begin{figure*}[!t]
 \centering
 \includegraphics[width=.90\textwidth]{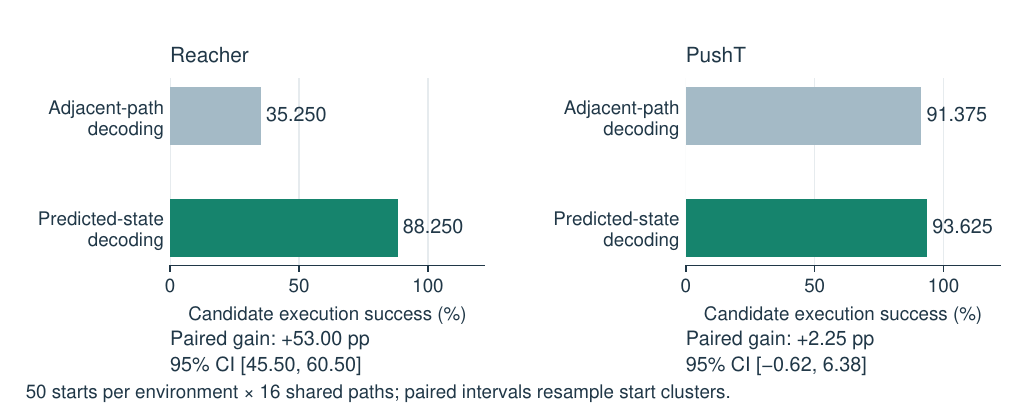}
 \caption{\textbf{Predicted-state decoding increases Reacher candidate executability.} Each environment uses 50 validation starts and 16 shared paths per start. Independently matched IDMs decode the same paths. Every candidate is executed for up to 25 controls. The 95\% intervals describe paired success-rate gains, computed by start-cluster bootstrap.}
 \label{fig:execution}
\end{figure*}

\subsection{Predicted-state decoding improves candidate executability}
\paragraph*{Execution of shared path candidates.}
Predicted-state decoding increases Reacher candidate success from 35.25\% to 88.25\%, a gain of 53.00 percentage points with a paired 95\% interval of $[45.50,60.50]$ (\figref{fig:execution}). At each of 50 validation starts, two independently matched IDMs decode the same 16 flow paths using adjacent-path or predicted-state conditioning. Both use the same frozen world model and restored physical start. Executing every candidate for up to 25 controls yields 1,600 executions per scene across the two decoders.

Candidate success measures whether an individual decoded path is executable. Successful candidate coverage measures whether a start has at least one successful candidate; selected-candidate success measures whether the candidate chosen by model-based ranking succeeds. In Reacher, successful candidates cover 50/50 starts with predicted-state decoding and 43/50 with adjacent-path decoding. Ranking selects successful candidates at 48/50 and 37/50 starts, respectively. The improvement thus reaches both candidate availability and the final selection.

PushT starts from higher candidate success: 91.375\% for adjacent-path decoding and 93.625\% for predicted-state decoding. The gain is 2.25 percentage points, with a paired 95\% interval of $[-0.62,6.38]$; both decoders select successful candidates at 49/50 starts. Supplementary Section~E.5 reports coverage statistics and continuous selection costs alongside these execution outcomes (Tables~S9--S11).

\paragraph*{Replication with two additional planner initializations.}
Two further planner initializations repeat the comparison for Reacher and PushT with each scene's world model fixed and the original ten-epoch training schedule. Each initialization produces a shared Flow and two separately matched IDMs: predicted-state decoding and path-initial-memory decoding with adjacent desired points. Both decoders receive the same 16 paths and inverse-CDF random numbers at each of 50 common validation roots. Physical states are restored before each candidate execution.

\begin{table*}[t]
\centering\small
\caption{Shared-path replication with two additional planner initializations.}
\label{tab:planner_replication}
\begin{tabular}{llrrr}
\toprule
Environment & Primary endpoint & Difference (pp) & Paired 95\% interval (pp) & Holm $p$\\
\midrule
Reacher & Successful candidate coverage & $+12$ & $[5,20]$ & 0.00621\\
Reacher & Selected candidate success & $+26$ & $[15,37]$ & 0.00016\\
PushT & Successful candidate coverage & $0$ & $[0,0]$ & 1.00000\\
PushT & Selected candidate success & $-1$ & $[-7,5]$ & 1.00000\\
\bottomrule
\end{tabular}
\par\smallskip\begin{minipage}{0.98\textwidth}\footnotesize
Differences are predicted-state minus path-initial-memory decoding. Intervals use paired root clusters, with the two initialization differences averaged within each root. Holm adjustment covers both endpoints in both scenes. PushT coverage is saturated for both decoders on all evaluated roots.\end{minipage}
\end{table*}

The two primary endpoints are successful candidate coverage and selected-candidate success. The paired decoder difference is averaged over the two initializations within each root. Inference uses 50 root clusters, 10,000 bootstrap samples, and 100,000 sign-flip samples, with Holm adjustment across the two endpoints in both scenes. This confirmatory family uses the two additional initializations; the original candidate-execution experiment supplies the separate per-candidate measurement above.

Reacher coverage rises by 12 percentage points (95\% interval $[5,20]$, Holm $p=0.00621$), and selected-candidate success rises by 26 points ($[15,37]$, $p=0.00016$). Predicted-state decoding achieves 50/50 coverage in both initializations, compared with 43/50 and 45/50. Selected successes are 49/50 and 47/50, compared with 36/50 and 34/50. In PushT, both decoders cover all 50 roots in each initialization; the selected-success difference is $-1$ point, with an interval of $[-7,5]$ and Holm $p=1$. Table~\ref{tab:planner_replication} reports the full four-endpoint family. The Reacher gains show that conditioning action construction on predicted arrival states improves both the availability and selection of executable shared paths.

\subsection{Planning success and computational cost}
\label{sec:planning_cost}
With the same frozen CoFa world model, the Flow/IDM planner achieves 98.8\% mean terminal success across the four scenes, compared with 87.5\% for the default CEM configurations. The corresponding speedups in median end-to-end latency of a warmed first planning call are 2.85--7.22-fold. Flow bounds decoded chunks before model rollout; CEM uses its native candidate-action and elite-mean output interfaces. Supplementary Section~F.1 shows all tested CEM iterations and flow candidate counts, including low-latency single-iteration searches, so planning latency and completion can be read together (Table~S13 and Fig.~S3).

The four training stages take a total of 5.31--6.99 hours per scene on a single 6\,GB RTX 3060 Laptop GPU (Supplementary Table~S15). These measurements cover the training loops and exclude data preparation, feature caching, and statistics fitting. Deployment size counts every required frozen and trainable module. Together with the cross-scene repeatability and direct mechanism tests, the measurements characterize a compact system whose physical state supports efficient action generation.

\section{Discussion}
\label{sec:discussion}
\subsection{Implications for state-based planning}
The two mechanisms make the state used next reflect the computation that precedes it. Correction writeback retains the jointly adjusted configuration, relations, and dynamics offsets, allowing the current correction to influence later transitions. Its effect therefore extends beyond reconciling the current output. Predicted-state decoding applies the same principle to action construction: each action chunk starts from the state predicted to follow the preceding chunk, accounting for predicted departures from the desired path. Together, these operations connect physical consistency, recurrent prediction, and action construction.

The Reacher and PushT results show different room for improvement in action construction. In Reacher, changing the decoder makes more shared paths executable and improves both successful-candidate coverage and selected-candidate success. In the original PushT shared-path test, adjacent-path decoding already achieves high candidate success and near-ceiling selected success; the additional planner initializations also yield closely matched selected success. This contrast helps explain the smaller measured decoding benefit in PushT. On PushT, the writeback-trained model depends strongly on the state it carries between predictions. A model trained throughout with output-only correction reaches a similar position error at control 25. On Reacher, the structured-memory system completed more tasks on the first plan in both cohorts. The estimated gain was 6.8 percentage points on the original benchmark and 4.8 points on the held-out tasks. After replanning, both systems completed 248 of 250 held-out tasks.

\subsection{Limitations and future directions}
Scene transfer currently requires additional configuration. CoFa-Plan relies on offline physical supervision, predefined relations, and weights trained separately for each scene. The shared implementation simplifies model construction, but extending it to new scenes still requires specifying the physical quantities and relations used during learning. Future work will investigate reduced physical-label requirements, learned relations, and transfer across scenes and dynamics.

Long-horizon planning also leaves unresolved failures. Large completes 203 of 250 Cube-double tasks with 128 candidates, and increasing the candidate count to 256 does not improve success. At these tested budgets, more sampling alone does not close the remaining gap. A next step is to distinguish failures of candidate generation, action decoding, and model-based ranking, then improve the responsible component through better path proposals, action construction, or selection criteria. A complementary direction is to distill planner decisions into a compact visual policy for latency-sensitive deployment.

\section{Conclusion}
\method\ makes the state used next reflect the correction and action that came before it. Its state factorization assigns distinct roles to configuration, base hidden memory, recurrent relations, and correction offsets, while the complementary configuration--appearance representation supports path generation. Joint physical writeback carries the corrected configuration and relations, together with the dynamics correction offset, into subsequent predictions. Predicted-state decoding turns a generated path into actions by constructing each new chunk from the state predicted to follow the preceding one. This principle supports 98.43\% mean four-scene success with approximately 6.6 million deployed parameters and 81.2\% Cube-double success with a 53.22\,ms latency for the first planning call in the Large configuration. Persistent physical state is a practical foundation for compact generative visual planning.

\section*{Acknowledgment}
OpenAI Codex (GPT-6.2 Astra) was used as a writing assistant to help organize drafts, refine text, and ensure consistency between arguments and project deliverables. Additionally, it assisted in writing scripts for generating charts and figures, as well as in formatting the document in LaTeX. The authors were responsible for verifying every formula, citation, research finding, and scientific argument in the submitted version.

\bibliographystyle{IEEEtran}
\bibliography{references}
\end{document}